\documentclass[letterpaper]{article} 
\usepackage{aaai2027}  
\usepackage[hyphens]{url}  
\usepackage{graphicx} 
\usepackage{natbib}  
\usepackage{caption} 
\usepackage{booktabs}
\usepackage{amsmath}
\usepackage{amssymb}
\usepackage{multirow}

\newcommand{\name}{Attention Harness}
\newcommand{\gain}[1]{{\footnotesize\textcolor{green!45!black}{($+$#1)}}}
\newcommand{\drop}[1]{{\footnotesize\textcolor{red!65!black}{($-$#1)}}}

\title{Attention Harness:\\
An Intrinsic Dashboard for Monitoring Visual Reasoning}
\author{
    Jianmin Chen\textsuperscript{\rm 1}\equalcontrib,
    Jiaqi Tang\textsuperscript{\rm 2}\equalcontrib,
    Wei Wei\textsuperscript{\rm 1}\corresponding,
    Yuyang Xia\textsuperscript{\rm 1},
    Ruizheng Wu\textsuperscript{\rm 3},\\
    Pengguang Chen\textsuperscript{\rm 3},
    Jiangbo Lu\textsuperscript{\rm 3},
    Shu Liu\textsuperscript{\rm 3},
    Botong Geng\textsuperscript{\rm 1},
    Yingying Yan\textsuperscript{\rm 1},\\
    Qianzhou Wang\textsuperscript{\rm 1},
    Lei Zhang\textsuperscript{\rm 1},
    Qifeng Chen\textsuperscript{\rm 2}
}
\affiliations{
    \textsuperscript{\rm 1}Northwestern Polytechnical University\\
    \textsuperscript{\rm 2}The Hong Kong University of Science and Technology\\
    \textsuperscript{\rm 3}SmartMore\\
    weiweinwpu@nwpu.edu.cn
}

\begin{document}

\maketitle

\begin{abstract}
Reliable visual reasoning requires a model to keep its evolving reasoning aligned with image evidence. Yet, as generation proceeds, text can dominate the context, causing visual attention to weaken or concentrate on regions irrelevant to the current inference. This imbalance can allow unsupported intermediate claims to propagate into coherent conclusions that remain insufficiently grounded in the image. Existing approaches improve the retention of visual information, but typically apply visual support uniformly and do not adapt supervision as reasoning evolves. We introduce \textbf{\name{}}, an inference-time framework that monitors and guides a fixed multimodal actor without parameter updates. To this end, \name{} jointly considers intrinsic visual attention signals and the current reasoning context to determine when a visual check is needed and which visual evidence to inspect, issuing a bounded, targeted intervention. Its guidance neither revises prior content nor supplies answers; the actor remains solely responsible for deriving the reasoning steps and final answer. Experiments across diverse multimodal reasoning benchmarks demonstrate consistent improvements across model families and scales. On Qwen3-VL-4B, \name{} achieves a more favorable accuracy--latency trade-off than all evaluated sampling-based methods across both mathematical and vision-dependent reasoning benchmarks.
\end{abstract}

\begin{links}
    \link{Code}{https://github.com/Ch921-cell/Attention-Harness}
\end{links}

\section{Introduction}
\label{sec:intro}

Visual reasoning is a fundamental capability of multimodal large language models (MLLMs). It enables models to move beyond identifying the content of an image and to infer the implications of the entities, structures, and relationships depicted within it \citep{alayrac2022flamingo,li2023blip2,liu2023visual,huang-etal-2026-jx4mei,huang-etal-2026-cat,yan2026connectboostingmllmsdynamic}. This capability is essential in tasks where the correct answer cannot be derived from a single visual cue, such as chart analysis \citep{masry2022chartqa,methani2020plotqa}, diagram understanding \citep{kembhavi2016ai2d,lu2021inter}, scientific question answering \citep{lu2022learn}, and visual mathematical reasoning \citep{lu2024mathvista,zhang2024MathVerse,qiao2025we,xiao2024logicvista,yue2024mmmu}. Success in these settings requires the model to maintain consistent alignment between its evolving reasoning trajectory and the visual evidence throughout the generation process.

\begin{figure}[!t]
\centering
\includegraphics[width=1.0\columnwidth]{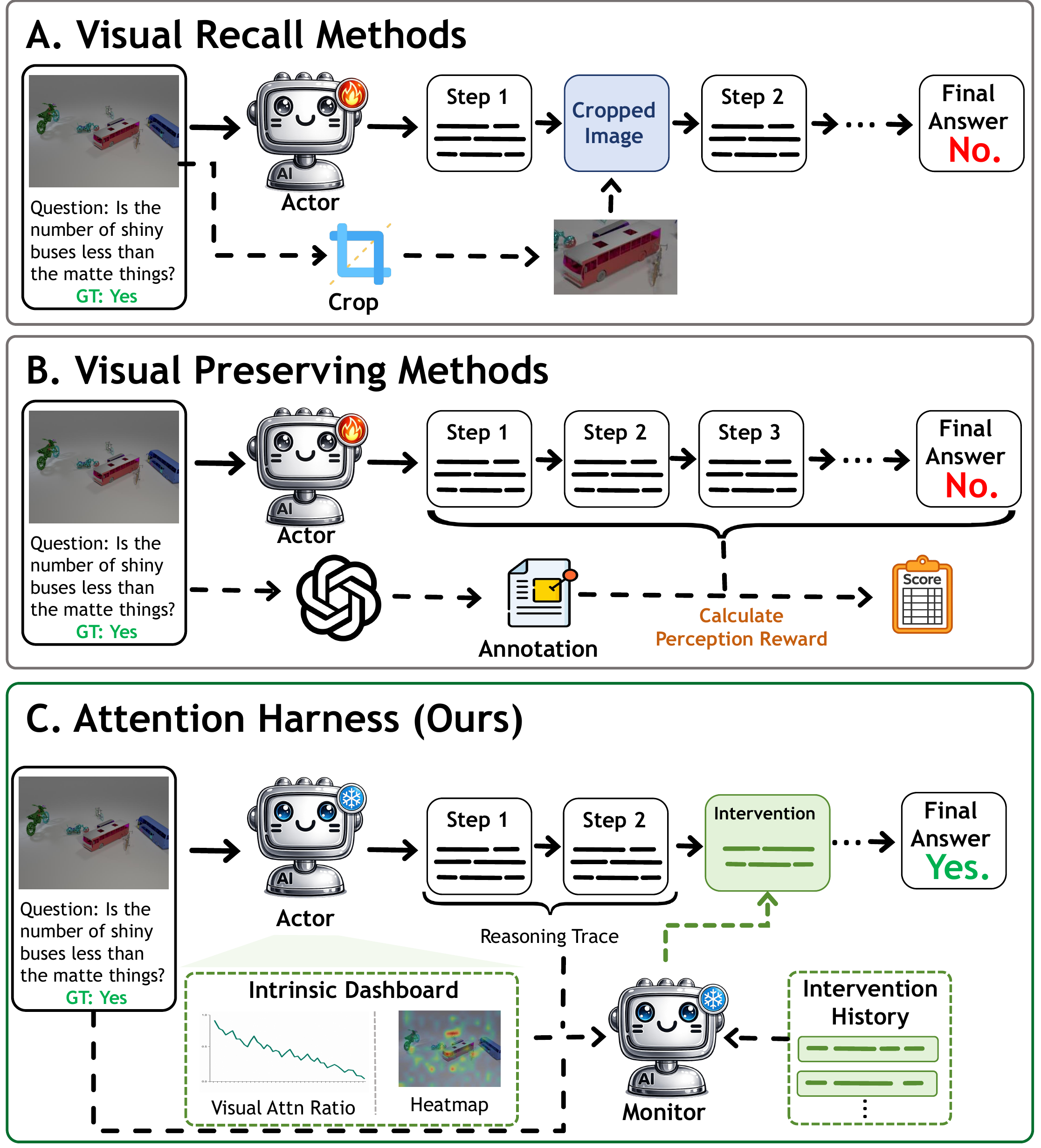}
\caption{Representative methods for enhancing visual capabilities: (A) Visual Recall methods revisit selected image crops during reasoning; (B) Visual Preserving methods derive supervisory signals from annotations to retain visual information; (C) \name{} intervenes adaptively during reasoning.}
\label{fig:motivation}
\end{figure}

Maintaining such alignment becomes increasingly challenging as the reasoning trace grows longer. The accumulated textual context exerts a progressively stronger influence on subsequent generation, which may encourage the model to continue elaborating on its previous statements rather than returning to the image \citep{wei2022chain,zhang2023multimodalcot,sun2025mitigating,tian2025more,yang2025lookback}. As a result, attention to visual information may gradually diminish. Even when visual attention remains active, it may focus on image regions that are irrelevant to the inference required at the current reasoning step. Unsupported intermediate claims can therefore propagate through subsequent steps and eventually form a rationale that appears fluent and internally coherent but is insufficiently supported by the image. This failure poses a fundamental challenge to the reliability of visual reasoning because the generated trace alone does not indicate whether each intermediate inference remains supported by the visual evidence.

One line of work adopts Visual Recall methods, which crop task-relevant image regions and reintroduce them during later reasoning steps, as illustrated in Figure~\ref{fig:motivation}(A) \citep{sun2025mitigating}. Another line uses Visual Preserving methods, which introduce visually related probing questions or supervisory signals from annotations to retain visual information throughout reasoning, as shown in Figure~\ref{fig:motivation}(B) \citep{yang2025lookback,tian2025more,wang2026visually}. Although these approaches can help recover or retain visual information during reasoning, they do not explicitly adapt the form and timing of visual support to the changing needs of individual steps. Because different steps may require different visual evidence or checks, a single visual-support strategy may leave some inferences insufficiently grounded while adding unnecessary guidance to others.

To overcome this limitation, we propose \textbf{\name{}}, an inference-time framework that augments a fixed multimodal actor with step-level monitoring and selective visual intervention, as illustrated in Figure~\ref{fig:motivation}(C). After each reasoning step, the \emph{Intrinsic Dashboard} records the token-level visual attention ratio curve and the spatial heatmap of the latest completed actor step. The monitor reviews these signals together with the partial reasoning trajectory and returns either \texttt{NO\_INTERVENTION} or one visual-check intervention. An accepted intervention is appended to the actor context to direct subsequent reasoning back to the image evidence. The \emph{Intervention History} records accepted interventions so that later decisions can avoid exact repetitions while accounting for earlier guidance.

This design enables targeted visual supervision across reasoning steps while preserving the actor's autonomy in generating the reasoning trajectory. By restricting the monitor to a compact set of structured visual checks, \name{} turns open-ended feedback generation into bounded intervention selection \citep{ahn2022can,liu2026toolscope}. This formulation reduces response ambiguity and keeps the monitor focused on whether and how the actor should re-examine visual evidence.

We evaluate \name{} on Qwen3-VL and InternVL3.5 actors at 4B and 8B scales across mathematical and vision-dependent reasoning benchmarks. Controlled comparisons and ablation studies quantify the gains of the full framework and its individual components, while analyses show that interventions coincide with sustained visual attention during extended reasoning. Our main contributions are summarized as follows:

\begin{itemize}
    \item We formulate sustained alignment between reasoning and visual evidence as a dynamic supervision problem: visual support should adapt to the changing needs of individual reasoning steps rather than be applied uniformly throughout the trajectory.

    \item We propose \name{}, an inference-time framework that combines an Intrinsic Dashboard, a monitor instantiated from the same fixed model checkpoint under a role-specific prompt, structured visual-check skills, and an Intervention History to monitor visual attention and selectively guide a fixed actor without parameter updates.

    \item We evaluate the method on Qwen3-VL and InternVL3.5 actors at 4B and 8B scales across mathematical and vision-dependent reasoning benchmarks and observe consistent gains in all matched actor configurations. Comparisons with sampling-based inference-time scaling methods show a favorable accuracy--efficiency trade-off.
\end{itemize}

\begin{figure*}[!t]
\centering
\includegraphics[width=0.9\textwidth]{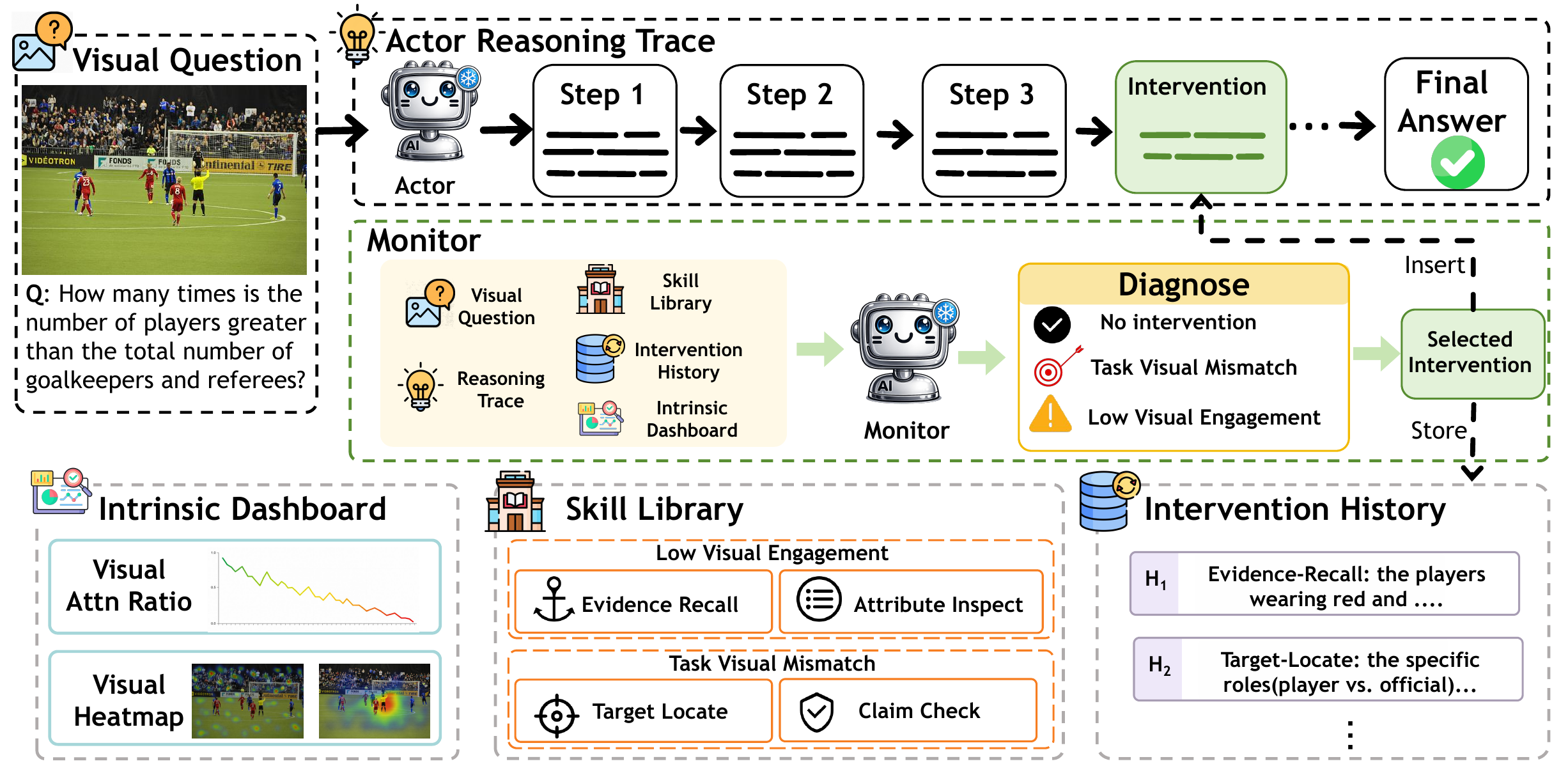}
\caption{Overview of \name{}. A fixed actor generates the reasoning trace, while the harness builds an Intrinsic Dashboard from the token-level visual attention ratio curve and the spatial heatmap of the latest completed actor step. The monitor reviews the Dashboard together with the partial trace and returns either \texttt{NO\_INTERVENTION} or one bounded visual-check intervention. The Intervention History supplies accepted interventions to later reviews.}
\label{fig:method}
\end{figure*}

\section{Related Work}

\subsection{Visual Evidence in Multimodal Reasoning}

Multimodal reasoning requires models to revisit image evidence as textual context accumulates. Existing methods reintroduce cropped regions or use visually grounded probes and training objectives to sustain access to image information \citep{liu2024paying,sun2025mitigating,yang2025lookback,tian2025more,wang2026visually,tang2026robust,tang2026robustu}. However, continued visual attention does not ensure that the current inference uses the relevant object, region, or relation \citep{huang2026many}. Moreover, attention weights are not causal explanations of predictions \citep{jain2019attention,serrano2019attention}. We therefore treat temporal and spatial attention patterns only as monitoring signals. Rather than applying visual support uniformly throughout the trajectory, \name{} uses them to determine when a visual-check intervention is needed and what evidence should be re-examined.

\subsection{Harnesses and Inference-Time Control}

Inference-time methods organize generation through tool use, search, or iterative refinement \citep{yao2023react,schick2023toolformer,yao2023tree,shinn2023reflexion,madaan2023selfrefine}. Representative mechanisms interleave reasoning with environment interactions, issue API calls, search candidate states, or use feedback to improve later attempts. Across these methods, intermediate outputs guide subsequent computation instead of relying on a single uninterrupted decoding pass. Model harnesses more broadly coordinate traces, memory, observability, and history-aware control \citep{pan2026natural,zhou2026externalization,ning2026code,lee2026meta,lin2026agentic}. \name{} adopts this perspective within a single actor trajectory: its monitor does not generate reasoning, revise prior steps, or answer the question; it returns only \texttt{NO\_INTERVENTION} or one bounded visual-check intervention, leaving the reasoning process and final answer to the actor.

\section{Methodology}

\subsection{Preliminaries}

\paragraph{Problem Formulation.}
Given an image $I$ and a question $q$, a fixed multimodal actor $M$ generates a sequence of reasoning steps $Y_{1:T}=(y_1,\ldots,y_T)$ of length $T$, followed by a final answer $\hat a$. Let $Y_{<j}=(y_1,\ldots,y_{j-1})$ denote the prefix of the actor reasoning trace before actor step $j$. Generation can be written as
\begin{equation}
    y_j \sim p_M(\cdot \mid I,q,Y_{<j}),
    \qquad
    \hat a \sim p_M(\cdot \mid I,q,Y_{1:T}).
    \label{eq:problem-formulation}
\end{equation}
Although the image remains available throughout generation, the growing textual prefix has an increasing influence on later steps. The actor may therefore continue from its own earlier statements without checking the image evidence needed by the current inference. Once an unsupported statement enters the prefix, later steps can build on it and carry the error to the final answer.

\paragraph{Overview.}
\name{} pairs a fixed actor with a monitor instantiated from the same model checkpoint. The actor generates the reasoning trace and final answer. The monitor reviews each step, returning \texttt{NO\_INTERVENTION} or one bounded visual-check intervention. The harness summarizes the actor's visual attention in an Intrinsic Dashboard and appends each accepted intervention to the actor context, after which the actor continues without revising earlier actor steps. To control auxiliary inference cost and intervention frequency, \name{} imposes a budget $K$ on the number of accepted interventions per trajectory. Figure~\ref{fig:method} illustrates the overall framework; the following subsections define its components.

\subsection{Intrinsic Dashboard}
The Intrinsic Dashboard records the token-level visual attention ratio curve and the spatial heatmap of the latest completed actor step. The two views capture complementary signals: the curve tracks how relative attention to image tokens changes across generated tokens, whereas the heatmap localizes where visual attention concentrates during the current step, enabling the monitor to assess spatial alignment with the ongoing inference. Following \citet{jian-etal-2025-look}, we compute both signals from the final transformer layer and average over all attention heads.

\paragraph{Visual Attention Ratio Curve.}
To track visual attention throughout generation, we compute a visual attention ratio for each actor-generated token. Let $\mathcal{R}_j$ denote the content-token indices of actor step $y_j$, excluding structural step markers and inserted interventions; let $\mathcal{V}$ denote the image-token indices and $\mathcal{T}_t$ the non-image context-token indices visible to token $t\in\mathcal{R}_j$. We write $\mathbf{A}^{(L,h)}_{t,k}$ for the attention weight from query token $t$ to key token $k$ in the final layer $L$ and head $h\in\{1,\ldots,H\}$.

For each token $t\in\mathcal{R}_j$, we compute the token-count-normalized visual attention ratio
\begin{equation}
    r_t =
    \frac{1}{H}\sum_{h=1}^{H}
    \frac{
        |\mathcal{V}|^{-1}
        \sum_{k\in\mathcal{V}}\mathbf{A}^{(L,h)}_{t,k}
    }{
        |\mathcal{T}_t|^{-1}
        \sum_{k\in\mathcal{T}_t}\mathbf{A}^{(L,h)}_{t,k}
        + \epsilon
    },
    \label{eq:ratio}
\end{equation}
where $\epsilon=10^{-8}$ prevents division by zero. Dividing by $|\mathcal{V}|$ and $|\mathcal{T}_t|$ makes the image and non-image attention terms comparable despite their different token counts. Tracking this ratio across successive tokens reveals how the actor's relative attention to visual evidence changes as reasoning progresses.

\paragraph{Spatial Heatmap.}
The visual attention ratio curve characterizes how the strength of visual attention changes during generation, but it does not indicate which image regions receive that attention. At review point $j$, we therefore construct a spatial heatmap for the latest completed actor step $j$. This step-level representation summarizes the current spatial focus while avoiding the variability and visual redundancy of displaying a separate heatmap for every generated token.

For a token $t\in\mathcal{R}_j$, its attention to image tokens defines a token-level spatial distribution over the actor's vision-token grid. Let $m(\cdot)$ map each image token $k\in\mathcal{V}$ to its corresponding patch on the vision-token grid. We normalize the attention within the image-token set and average the resulting token-level distributions over all tokens in actor step $j$ and all attention heads:
\begin{equation}
    \Pi_j(p)
    =
    \frac{1}{H|\mathcal{R}_j|}
    \sum_{t\in\mathcal{R}_j}
    \sum_{h=1}^{H}
    \sum_{\substack{k\in\mathcal{V}\\m(k)=p}}
    \frac{
        \mathbf{A}^{(L,h)}_{t,k}
    }{
        \sum_{k'\in\mathcal{V}}
        \mathbf{A}^{(L,h)}_{t,k'}
        + \epsilon
    }.
    \label{eq:heatmap}
\end{equation}
The resulting $\Pi_j$ is the spatial heatmap of the latest completed actor step. For models that resize, pad, or tile the input image, the inverse preprocessing transform maps the patch values back to the original image coordinates.

The Intrinsic Dashboard is therefore defined as
\begin{equation}
    d_j = (G_j,\Pi_j),
    \label{eq:dashboard}
\end{equation}
where $G_j$ records the ordered sequence of token-level ratios $(r_t)$ across $\mathcal{R}_1,\ldots,\mathcal{R}_j$, and $\Pi_j$ summarizes the spatial attention of the latest completed actor step. Both $G_j$ and $\Pi_j$ are provided to the monitor as rendered images.

\subsection{Monitor}

The monitor is instantiated from the same fixed model checkpoint under a role-specific prompt. At each review point, it returns exactly one output from a bounded intervention space: either \texttt{NO\_INTERVENTION} or one proposed visual-check intervention. The monitor does not extend the reasoning trace, revise earlier actor steps, or produce the final answer.

At review point $j$, the monitor receives the role-specific prompt, the original image $I$, the question $q$, the partial actor trace $Y_{1:j}$, the Intrinsic Dashboard $d_j=(G_j,\Pi_j)$, and the Intervention History $\mathcal{B}_j$. It is also provided with the fixed Skill Library $\mathcal{S}$, which defines the available visual-check interventions. The image provides the visual evidence for direct inspection, the trace identifies the current inference, the Dashboard summarizes its temporal and spatial attention patterns, and the history records the accepted interventions from earlier review points.

Formally, the monitor output is
\begin{equation}
    o_j \in \{\texttt{NO\_INTERVENTION}\}
    \cup \{\mathcal{I}_s(\theta_s):s\in\mathcal{S}\},
    \label{eq:monitor-grammar}
\end{equation}
where $\mathcal{S}$ denotes the Skill Library, $\mathcal{I}_s$ is the fixed intervention template for skill $s$, and $\theta_s$ contains its slot values. If $o_j=\texttt{NO\_INTERVENTION}$, the actor continues without an inserted intervention. Otherwise, the harness accepts the proposed intervention and appends it to the actor context before generation resumes.

\subsection{Skill Library}

The Skill Library defines four structured visual-check interventions available to the monitor. Each intervention prompts the actor to re-examine the visual evidence without providing additional reasoning or an answer.

Conceptually, the four skills are organized around two recurring visual-grounding failure modes rather than a fixed routing rule. \emph{Low Visual Engagement} describes a step that makes insufficient use of image evidence relevant to the current inference. \emph{Task Visual Mismatch} describes a step whose visual focus is not aligned with the object, region, attribute, or relation required by the current inference. The monitor selects an intervention directly from the full Skill Library.

\textsc{Evidence-Recall} asks the actor to re-examine the main visual subject specified by the question, while \textsc{Attribute-Inspect} focuses on a particular attribute or relation of a known subject. These two skills target \emph{Low Visual Engagement}, where the current reasoning makes limited use of relevant visual evidence.

\textsc{Target-Locate} asks the actor to locate a relevant entity or image region, while \textsc{Claim-Check} asks the actor to verify an explicit visual claim in the completed reasoning trace. These two skills address \emph{Task Visual Mismatch}, where the current visual focus does not support the ongoing inference.

Each skill defines a structured visual-check intervention $\mathcal{I}_s(\theta_s)$, where $\theta_s$ specifies the visual content to be checked. The slot values specify the target object, attribute, region, or claim to be verified from the question or partial trace.

\subsection{Intervention History}

The Intervention History provides the monitor with an explicit record of the accepted interventions introduced earlier in the reasoning trajectory. This record helps the monitor interpret the current actor step in light of previous interventions, avoid requesting the same check repeatedly, and select a different or more specific check when further visual verification is needed.

Formally, let $\mathcal{B}_j=((s_\ell,\theta_\ell))_{\ell=1}^{n_j}$ denote the ordered list of $n_j$ accepted interventions prior to review point $j$, where each entry records the selected skill $s_\ell$ and its slot values $\theta_\ell$. Recording both fields allows the monitor to distinguish repeated checks from applications of the same skill to different visual targets.

\section{Experiments}

\begin{table*}[!t]
    \renewcommand\arraystretch{1.08}
    \centering
    \small
    \setlength{\tabcolsep}{4pt}
        \begin{tabular*}{\textwidth}{@{\extracolsep{\fill}}lcccccccc@{}}
        \toprule
        {\multirow{2}{*}{Method}}
        & \multicolumn{3}{c}{Mathematical Reasoning}
        & {\multirow{2}{*}{\shortstack{Avg.\\Math}}}
        & \multicolumn{3}{c}{Vision-Dependent Reasoning}
        & {\multirow{2}{*}{\shortstack{Avg.\\Vision}}} \\
        \cmidrule(lr){2-4}
        \cmidrule(lr){6-8}
        & \shortstack{MathVista} & \shortstack{MathVerse} & \shortstack{We-Math}
        &
        & \shortstack{LogicVista} & \shortstack{MathVerse-V} & \shortstack{RealWorldQA}
        &  \\
        \midrule
        \multicolumn{9}{c}{\textit{\textbf{Actor baselines}}} \\
        \midrule
        Qwen3-VL-4B        & 69.30 & 41.90 & 41.62 & 50.94 & 47.87 & 30.33 & 70.33 & 49.51 \\
        Qwen3-VL-8B        & 72.70 & 61.68 & 45.14 & 59.84 & 51.45 & 37.82 & 70.59 & 53.29 \\
        InternVL3.5-4B     & 69.80 & 45.56 & 27.81 & 47.72 & 45.19 & 40.61 & 60.65 & 48.82 \\
        InternVL3.5-8B     & 72.10 & 45.81 & 32.76 & 50.22 & 51.00 & 40.99 & 65.75 & 52.58 \\
        VLAA-Thinker-7B    & 68.00 & 48.02 & 41.54 & 52.52 & 48.77 & 43.15 & 65.36 & 52.43 \\
        \midrule
        \multicolumn{9}{c}{\textit{\textbf{Visual-evidence baselines}}} \\
        \midrule
        TVC                & 62.10 & 39.19 & 32.46 & 44.58 & 38.70 & 30.45 & 62.22 & 43.79 \\
        VAPO               & 71.60 & 51.27 & 44.19 & 55.69 & 49.89 & 42.26 & 69.80 & 53.98 \\
        VGPO               & 73.70 & 53.30 & 39.62 & 55.54 & 48.99 & 39.21 & 68.62 & 52.27 \\
        \midrule
        \multicolumn{9}{c}{\textit{\textbf{Inference-time monitoring with \name{}}}} \\
        \midrule
        \begin{tabular}[c]{@{}l@{}}\textbf{Qwen3-VL-4B}\\\textbf{+\name{}}\end{tabular}        & 71.70 & 49.95 & 46.38 & \textbf{56.01}~\gain{5.07} & 49.89 & 45.94 & 70.71 & \textbf{55.51}~\gain{6.00} \\
        \begin{tabular}[c]{@{}l@{}}\textbf{Qwen3-VL-8B}\\\textbf{+\name{}}\end{tabular}        & 74.60 & 62.06 & 49.43 & \textbf{62.03}~\gain{2.19} & 52.34 & 48.86 & 71.37 & \textbf{57.52}~\gain{4.24} \\
        \begin{tabular}[c]{@{}l@{}}\textbf{InternVL3.5-4B}\\\textbf{+\name{}}\end{tabular}     & 70.10 & 47.11 & 38.19 & \textbf{51.80}~\gain{4.08} & 47.65 & 44.67 & 61.05 & \textbf{51.12}~\gain{2.31} \\
        \begin{tabular}[c]{@{}l@{}}\textbf{InternVL3.5-8B}\\\textbf{+\name{}}\end{tabular}     & 73.70 & 47.71 & 41.14 & \textbf{54.18}~\gain{3.96} & 53.46 & 43.40 & 67.85 & \textbf{54.90}~\gain{2.32} \\
        \bottomrule
        \end{tabular*}
\caption{Accuracy (\%) on mathematical and vision-dependent multimodal reasoning benchmarks. Rows labeled with \name{} use the same fixed actor as the corresponding actor-only row, and parenthesized values report absolute improvements in group averages computed from unrounded values.}
\label{tab:main_results}
\end{table*}

\subsection{Settings}

\paragraph{Benchmarks.}
We evaluate on two groups of multimodal reasoning benchmarks. The \textbf{mathematical reasoning} group contains MathVista \citep{lu2024mathvista}, MathVerse \citep{zhang2024MathVerse}, and We-Math \citep{qiao2025we}. The \textbf{vision-dependent reasoning} group contains LogicVista \citep{xiao2024logicvista}, MathVerse-V \citep{zhang2024MathVerse}, and RealWorldQA \citep{xai2024grok15v}.

\paragraph{Baselines.}
Table~\ref{tab:main_results} reports actor baselines and visual-evidence baselines. Our primary comparison pairs each Qwen3-VL-4B/8B \citep{bai2025qwen3} and InternVL3.5-4B/8B \citep{wang2025internvl3} actor-only run with its actor+\name{} run using the same checkpoint, model parameters, and decoding configuration. For reference, we also report the RL-trained reasoning model VLAA-Thinker-7B \citep{chen2025sft} under actor baselines alongside representative visual-evidence baselines, including TVC \citep{sun2025mitigating}, VAPO \citep{tian2025more}, and VGPO \citep{wang2026visually}.

\paragraph{Implementation Details.}
In all monitor-based settings, the monitor shares the same fixed checkpoint as the actor under a role-specific prompt. A review follows each completed actor step, with a budget of $K=10$ accepted interventions per trajectory.

\begin{table*}[!t]
    \centering
    \small
    \setlength{\tabcolsep}{3pt}
    \renewcommand\arraystretch{1.08}
    \begin{tabular*}{\textwidth}{@{\extracolsep{\fill}}lcccccccc@{}}
        \toprule
        {\multirow{2}{*}{Component Setting}}
        & \multicolumn{3}{c}{Mathematical Reasoning}
        & {\multirow{2}{*}{\shortstack{Avg.\\Math}}}
        & \multicolumn{3}{c}{Vision-Dependent Reasoning}
        & {\multirow{2}{*}{\shortstack{Avg.\\Vision}}} \\
        \cmidrule(lr){2-4}\cmidrule(lr){6-8}
        & \shortstack{MathVista} & \shortstack{MathVerse} & \shortstack{We-Math}
        &
        & \shortstack{LogicVista} & \shortstack{MathVerse-V} & \shortstack{RealWorldQA}
        & \\
        \midrule
        Actor only (w/o Monitor)
        & 69.30 & 41.90 & 41.62 & 50.94~\drop{5.07}
        & 47.87 & 30.33 & 70.33 & 49.51~\drop{6.00} \\
        \midrule
        w/o Dashboard
        & 69.90 & 44.01 & 43.10 & 52.34~\drop{3.67}
        & 47.42 & 31.72 & 70.33 & 49.82~\drop{5.69} \\
        w/o Skill Library
        & 69.50 & 45.30 & 45.71 & 53.50~\drop{2.51}
        & 48.10 & 35.02 & 67.97 & 50.36~\drop{5.15} \\
        w/o Intervention History
        & 70.30 & 48.09 & 46.29 & 54.89~\drop{1.12}
        & 49.83 & 43.90 & 70.59 & 54.77~\drop{0.74} \\
        \midrule
        \textbf{\name{} (Ours)}
        & \textbf{71.70} & \textbf{49.95} & \textbf{46.38} & \textbf{56.01}
        & \textbf{49.89} & \textbf{45.94} & \textbf{70.71} & \textbf{55.51} \\
        \bottomrule
    \end{tabular*}
    \caption{Component-level ablations on Qwen3-VL-4B (accuracy, \%). Parenthesized values show drops in group averages relative to the full method.}
    \label{tab:component_ablation}
\end{table*}
\subsection{Main Results}

\paragraph{Mathematical Reasoning.}
As shown in Table~\ref{tab:main_results}, \name{} improves average mathematical accuracy for all four actor configurations, with gains ranging from 2.19 to 5.07 points. All 12 matched scores increase across MathVista, MathVerse, and We-Math. The distribution of these gains differs by actor: Qwen3-VL-4B improves most on MathVerse, while the largest InternVL3.5 changes occur on We-Math. Qwen3-VL-8B has the smallest group-average gain, whereas the two InternVL3.5 scales improve by similar amounts. Overall, \name{} consistently improves all evaluated actors, with the largest gains concentrating on different benchmarks by model family.

\paragraph{Vision-Dependent Reasoning.}
We also observe consistent gains on LogicVista, MathVerse-V, and RealWorldQA. All 12 matched scores increase, and group-average gains range from 2.31 to 6.00 points. For both Qwen3-VL scales, the largest changes occur on MathVerse-V, while the RealWorldQA gains are comparatively small. InternVL3.5 shows more moderate group-average improvements; in particular, its 8B actor gains between 2.10 and 2.46 points on each of the three benchmarks. The gains across all evaluated settings suggest that the framework is not tied to a single type of visual relation or reasoning demand. Thus, improvements hold consistently across the vision-dependent group, while the gain distribution varies across actor families.

\paragraph{Across Model Families and Scales.}
Accuracy improves in all 24 matched comparisons across both task groups. Qwen3-VL gains more on vision-dependent reasoning than on mathematical reasoning at both scales, whereas InternVL3.5 shows the reverse pattern. Scale also affects the gain profile differently: Qwen3-VL-8B improves less than Qwen3-VL-4B on both group averages, while the 4B and 8B InternVL3.5 actors obtain nearly identical gains within each group. At the same time, the 8B actors retain higher absolute group averages than their 4B counterparts after applying \name{}. As a contextual reference, Qwen3-VL-4B with \name{} reaches 56.01\% on Avg. Math and 55.51\% on Avg. Vision, exceeding the group averages of TVC, VAPO, and VGPO without parameter updates. Together, these paired results show that the framework improves every evaluated configuration, while the magnitude and task distribution of the improvement depend on the actor family and scale.

\subsection{Case Study}

\begin{figure}[!t]
    \centering
    \includegraphics[width=1.0\columnwidth,keepaspectratio]{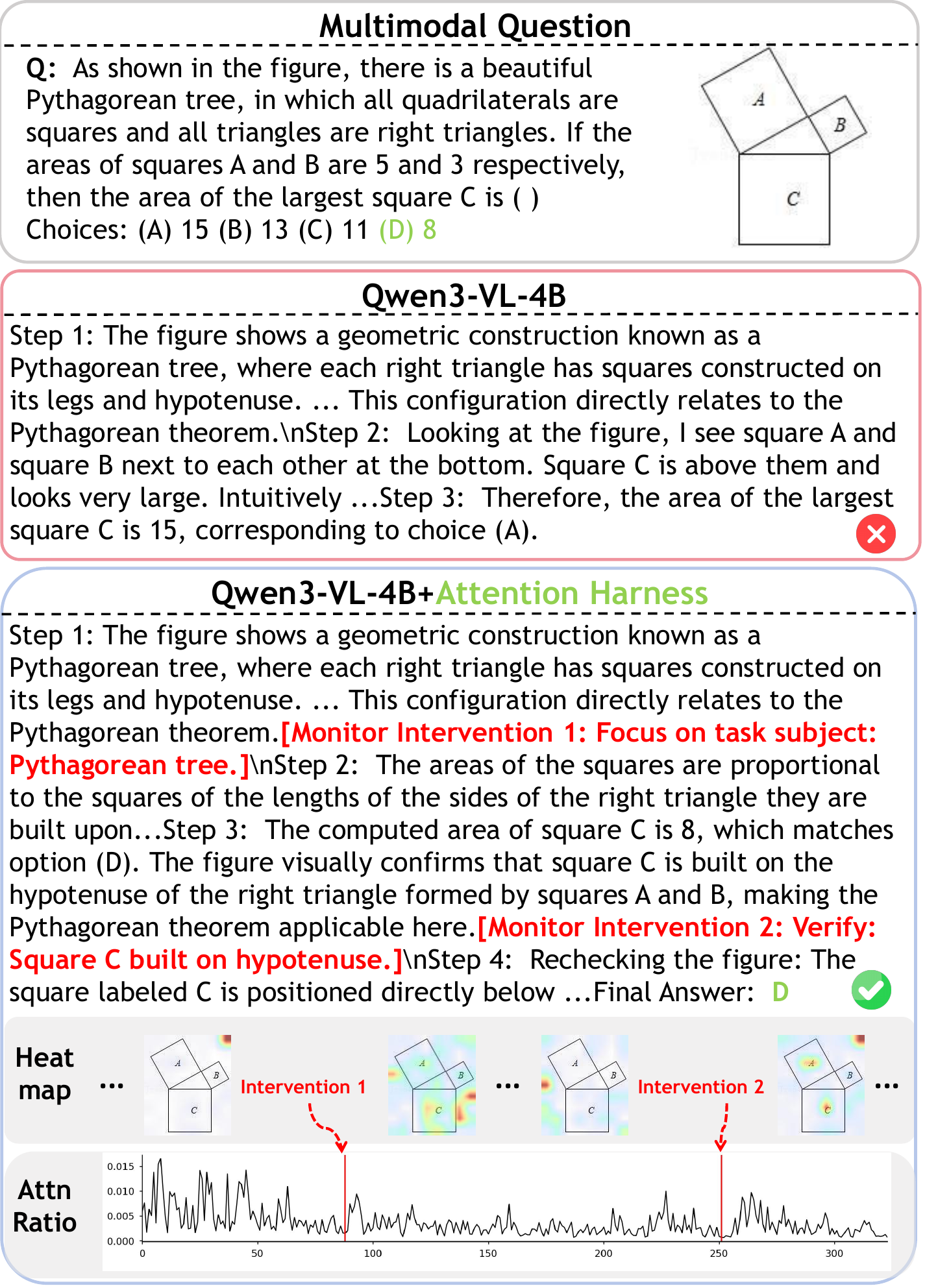}
    \caption{Qualitative comparison on a Pythagorean-tree problem.}
    \label{fig:case-study}
\end{figure}

Figure~\ref{fig:case-study} compares two trajectories on a Pythagorean-tree problem. The actor-only trajectory recognizes the construction but makes an unchecked visual interpretation and predicts 15 (A). With \name{}, \textsc{Evidence-Recall} prompts the actor to revisit the geometric structure and derive 8 (D), after which \textsc{Claim-Check} prompts the actor to verify that square $C$ lies on the hypotenuse. Around the two interventions, the visual attention ratio increases and the displayed heatmap focus shifts across the two review points toward the relevant geometry, illustrating a broad re-examination of the image followed by a claim-specific check while the actor remains responsible for the derivation and final answer.

\subsection{Ablation Study}

We conduct component and fine-grained ablations to evaluate the major modules, Dashboard signals, and intervention policy.

\paragraph{Component Ablations.}
Table~\ref{tab:component_ablation} compares the full framework with the actor-only baseline and variants that remove one component at a time.

\textbf{(i) Overall framework.}
The complete harness improves Avg. Math and Avg. Vision over the actor-only baseline by 5.07 and 6.00 points, respectively, showing that the monitoring-and-intervention path provides gains beyond the underlying actor.

\textbf{(ii) Intrinsic Dashboard.}
Removing the Dashboard causes the largest component-level drop, reducing Avg. Math by 3.67 points and Avg. Vision by 5.69 points. Because the monitor still receives the image, question, actor trace, and Intervention History, these results support the value of attention-derived temporal and spatial signals for monitor decisions.

\textbf{(iii) Skill Library.}
Without the Skill Library, the monitor generates intervention content directly rather than selecting one of the four predefined visual-check skills. This variant lowers Avg. Math and Avg. Vision by 2.51 and 5.15 points, respectively, supporting the effectiveness of structured visual-check skills, particularly on vision-dependent tasks. These skills help the monitor translate attention patterns into more targeted visual checks.

\textbf{(iv) Intervention History.}
Although removing Intervention History leads to a smaller drop in average accuracy than removing the Dashboard or the Skill Library, accuracy still declines on all six benchmarks. This consistent decline indicates that Intervention History contributes to performance even when the monitor has access to the actor's reasoning trace. An explicit record of prior checks may help the monitor identify which visual evidence still requires verification.

\paragraph{Fine-Grained Ablations.}
Table~\ref{tab:fine_ablation} isolates individual Dashboard signals and compares intervention policies.

\textbf{(i) Dashboard signals.}
Temporal Ratio Only retains $G_j$ without $\Pi_j$, whereas Spatial Heatmap Only retains $\Pi_j$ without $G_j$, with other components unchanged. Relative to \name{}, they reduce Avg. Math by 1.53 and 2.20 points and Avg. Vision by 2.32 and 1.73 points, respectively. Combining the two attention signals improves both group averages, suggesting that they provide complementary information. Temporal Ratio Only scores higher on mathematical reasoning, whereas Spatial Heatmap Only scores higher on vision-dependent reasoning.

\textbf{(ii) Intervention policy.}
Generic Visual Check replaces skill-specific checks with a generic reminder under adaptive monitoring. Fixed Visual Check presents the same reminder on a frequency-matched schedule. In both task groups, the full framework outperforms Generic Visual Check, which in turn outperforms Fixed Visual Check (Table~\ref{tab:fine_ablation}). These results highlight two complementary aspects of the policy---adaptive timing and targeted visual guidance.

\begin{table}[!t]
    \centering
    \small
    \renewcommand\arraystretch{1.08}
    \begin{tabular}{@{}lcc@{}}
        \toprule
        Fine-Grained Setting & Avg. Math & Avg. Vision \\
        \midrule
        \multicolumn{3}{@{}l}{\textbf{Dashboard Signals}} \\
        Temporal Ratio Only & 54.48 & 53.19 \\
        Spatial Heatmap Only & 53.81 & 53.78 \\
        \midrule
        \multicolumn{3}{@{}l}{\textbf{Intervention Policy}} \\
        Generic Visual Check & 54.28 & 53.38 \\
        Fixed Visual Check & 52.05 & 50.79 \\
        \midrule
        \textbf{\name{} (Ours)} & \textbf{56.01} & \textbf{55.51} \\
        \bottomrule
    \end{tabular}
    \caption{Fine-grained ablations on Qwen3-VL-4B. All results are accuracy (\%). All variants use the same actor, decoding configuration, and intervention budget; monitor-based variants also share the review schedule.}
    \label{tab:fine_ablation}
\end{table}

\subsection{Additional Analysis}

\begin{figure}[!t]
    \centering
    \includegraphics[width=1\columnwidth]{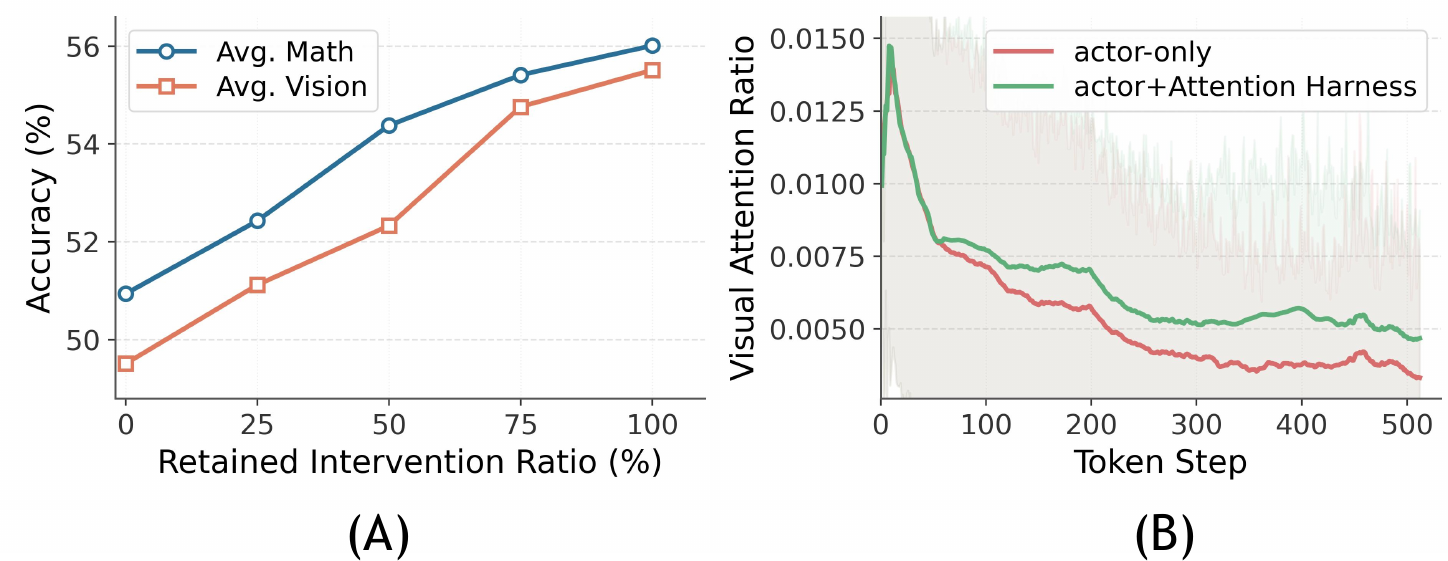}
\caption{Intervention and visual-attention analyses with Qwen3-VL-4B. Results are reported for the mathematical and vision-dependent benchmark groups. (A) Accuracy at different retention ratios for monitor-proposed interventions. (B) The visual attention ratio declines over decoding, but \name{} maintains a higher ratio at later token positions.}
    \label{fig:analysis}
\end{figure}

\begin{figure}[!t]
    \centering
    \includegraphics[width=1.0\columnwidth]{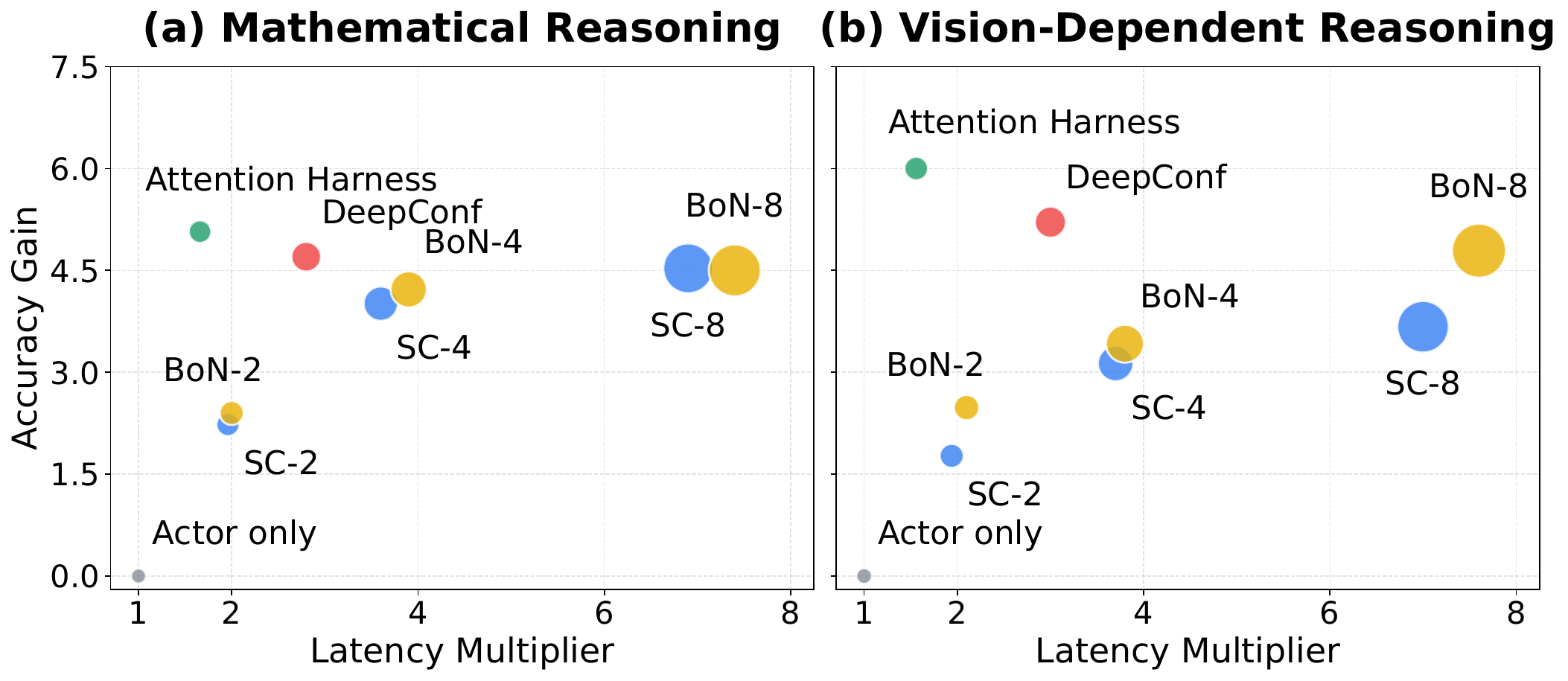}
    \caption{Accuracy--latency trade-off for Qwen3-VL-4B on (a) mathematical and (b) vision-dependent reasoning. The axes report latency normalized to actor-only inference and group-average accuracy gain; marker area is proportional to all tokens processed by the actor and auxiliary calls.}
    \label{fig:efficiency}
\end{figure}

\paragraph{Intervention-Retention Sensitivity.}
Figure~\ref{fig:analysis}(A) evaluates performance across retention ratios of monitor-proposed interventions, omitting rejected proposals before continuation. Both group averages improve monotonically from 0\% to 100\% retention, suggesting cumulative benefits from reviewing overlooked or misaligned visual evidence.

\paragraph{Visual Attention Ratio Dynamics.}
Figure~\ref{fig:analysis}(B) compares the token-level visual attention ratios for the actor-only baseline and the actor with Attention Harness. The two curves are similar early in generation, but the ratio remains higher with monitoring at later token positions. Because a trajectory can include multiple interventions, the curves capture the aggregate effect of monitoring without isolating the contribution of any individual intervention. These observations suggest that Attention Harness helps maintain the actor's attention to visual information as the reasoning trajectory unfolds.

\paragraph{Accuracy--Efficiency Analysis.}
Figure~\ref{fig:efficiency} compares \name{} with Self-Consistency \citep{wang2023selfconsistency} and Best-of-$N$ ($N\in\{2,4,8\}$), as well as DeepConf \citep{fu2025deepconf}, under the same hardware setting. Across both task groups, \name{} achieves the largest accuracy gain over the actor-only baseline with a relatively low latency multiplier. Scaling Self-Consistency and Best-of-$N$ from $N=2$ to $N=8$ steadily raises latency and token usage while still yielding smaller gains. By targeting visual checks along a single trajectory rather than multi-path sampling, \name{} offers a favorable accuracy--efficiency trade-off.

\section{Conclusion}
We introduced \name{}, an inference-time framework that guides visual reasoning without updating model parameters. The monitor uses visual attention patterns and the evolving reasoning trace to determine when to request a visual check and which evidence the actor should revisit. The actor alone generates the reasoning steps and final answer. \name{} improved accuracy on all six mathematical and vision-dependent reasoning benchmarks for the 4B and 8B variants of both Qwen3-VL and InternVL3.5. On Qwen3-VL-4B, removing any of the three components reduced average accuracy in both task groups. The full framework achieved higher average accuracy at lower latency than all evaluated sampling-based methods.

\section*{Acknowledgments}
This work was supported by the National Natural Science Foundation of China under Grants 62472359 and 62372379.

\bibliography{svil_refs}

\end{document}